\documentclass{article}
\usepackage{float,flafter,wrapfig}
\usepackage{salesforce,times}
\usepackage[T1]{fontenc}

\usepackage{amsmath,amsfonts,bm}

\def\eqref#1{equation~\ref{#1}}

\def\1{\bm{1}}

\DeclareMathAlphabet{\mathsfit}{\encodingdefault}{\sfdefault}{m}{sl}
\SetMathAlphabet{\mathsfit}{bold}{\encodingdefault}{\sfdefault}{bx}{n}

\usepackage{amsmath,amssymb,amsthm}
\usepackage{graphicx,booktabs,tabularx}
\newcommand{\submissionlogo}[1]{\includegraphics[width=#1]{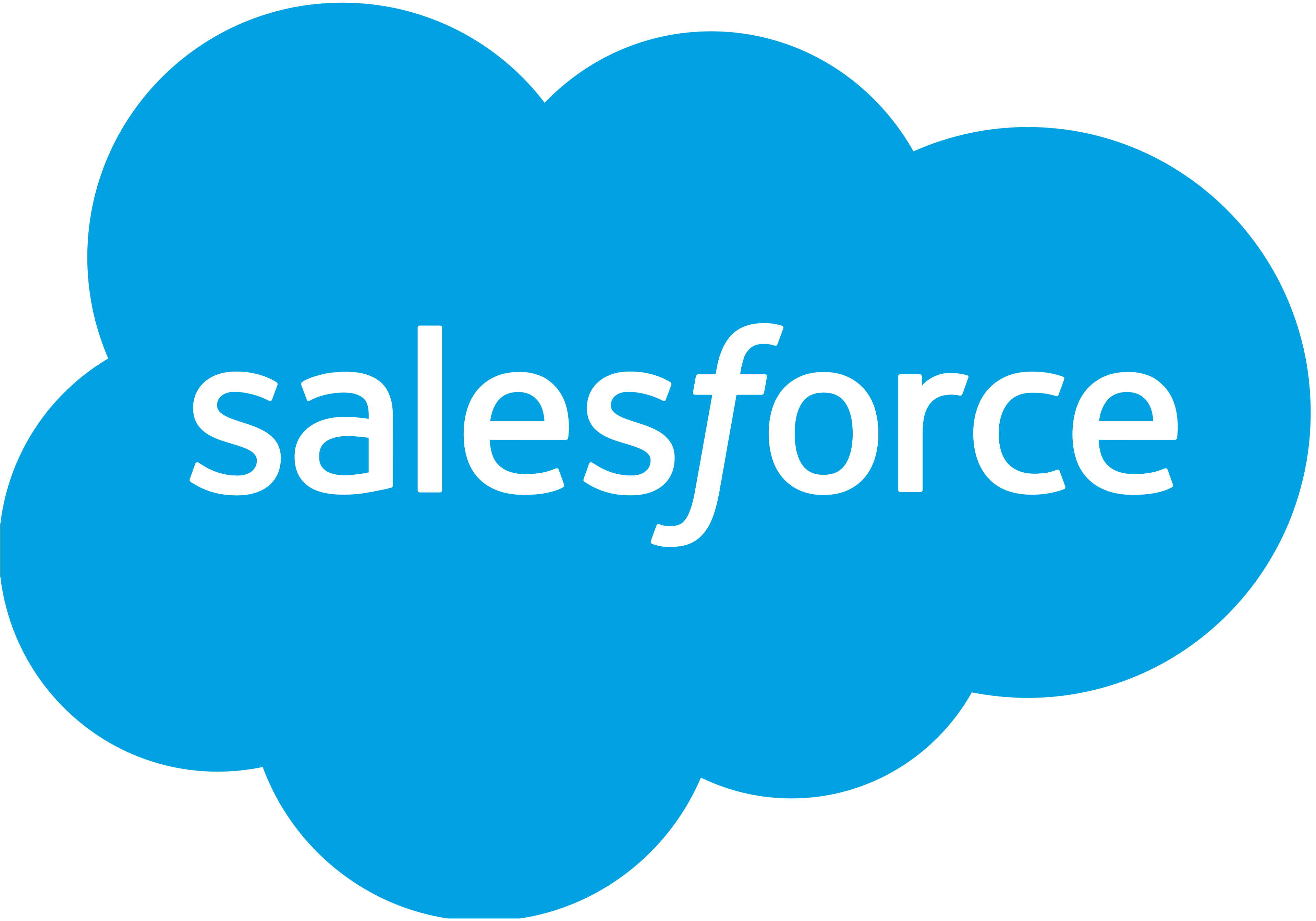}}
\usepackage{pifont}
\usepackage{flafter}
\usepackage{wrapfig}
\usepackage{needspace,capt-of}
\usepackage{placeins}
\usepackage{enumitem}
\usepackage{algorithm}
\usepackage{algpseudocode}
\usepackage{etoc}

\algrenewcommand\algorithmicrequire{\textbf{Input:}}
\algrenewcommand\algorithmicensure{\textbf{Output:}}

\setlist[itemize]{leftmargin=*,labelindent=0pt,labelsep=0.45em,itemsep=0.2em,topsep=0.4em,parsep=0pt}

\usepackage[table]{xcolor}
\usepackage{hyperref}
\usepackage{url}

\newcommand{\evohint}{EvoHint}

\newcommand{\sg}{\operatorname{sg}}
\newcommand{\clip}{\operatorname{clip}}
\newcommand{\tablerows}[1]{\csname @@input\endcsname #1 }

\title{\evohint{}: Evolving Agent Harnesses through a Learnable Hint Generator}
\sfsetauthors{\mbox{\textbf{Ziyan Jiang}\textsuperscript{1,2,\ensuremath{\dagger}}}, \mbox{\textbf{Yang Li}\textsuperscript{1,\ensuremath{\dagger}}}, \mbox{\textbf{Zeyu Leo Liu}\textsuperscript{1}}, \mbox{\textbf{Ye Liu}\textsuperscript{1}}, \mbox{\textbf{Shiyu Chang}\textsuperscript{2}}, \mbox{\textbf{Shafiq Joty}\textsuperscript{1}}, \mbox{\textbf{Semih Yavuz}\textsuperscript{1}}}
\sfsetaffiliation{\textsuperscript{1}Salesforce AI Research \quad \textsuperscript{2}UC Santa Barbara}
\sfsetauthornote{\textsuperscript{\ensuremath{\dagger}}Equal contribution.\\Contact: \texttt{ziyanjiang@ucsb.edu}}
\hypersetup{pdftitle={\evohint{}: Evolving Agent Harnesses through a Learnable Hint Generator},
  pdfauthor={Ziyan Jiang, Yang Li, Zeyu Leo Liu, Ye Liu, Shiyu Chang, Shafiq Joty, Semih Yavuz}}
\allowdisplaybreaks[1]
\begin{document}
\etocdepthtag.toc{main}
\maketitle

\begin{abstract}
Natural-language hints can guide language-model agent training, but their usefulness depends on the agent's current policy and can change as learning progresses. A central challenge is therefore to adapt hints to the evolving agent using feedback from task outcomes. We introduce \textbf{\evohint{}}, a framework that jointly trains an agent and a dedicated generator of \emph{reflective hints}: guidance conditioned on the agent's own attempt and optimized using rewards from subsequent hint-conditioned attempts. The generator draws on a persistent memory of effective hints, adapting retrieved hints to the observed attempt. Fresh same-task agent rollouts provide outcome feedback for generator training and select effective hints for memory updates, allowing guidance to adapt as the agent learns. We evaluate \evohint{} under reinforcement learning with and without on-policy self-distillation, alternating agent and generator updates so that the agent learns from generated hints while the generator adapts to the agent's evolving policy. Experiments on two agentic tasks (Search-QA and WebShop) and six mathematical reasoning benchmarks show improvements over the RLSD baseline across model scales, with gains of up to $5.6$ percentage points in agentic task accuracy and up to $3.1$ percentage points in average mathematical reasoning accuracy.
\end{abstract}

\section{Introduction}
\label{sec:intro}

\begin{figure}[!t]
\centering
\includegraphics[width=\linewidth]{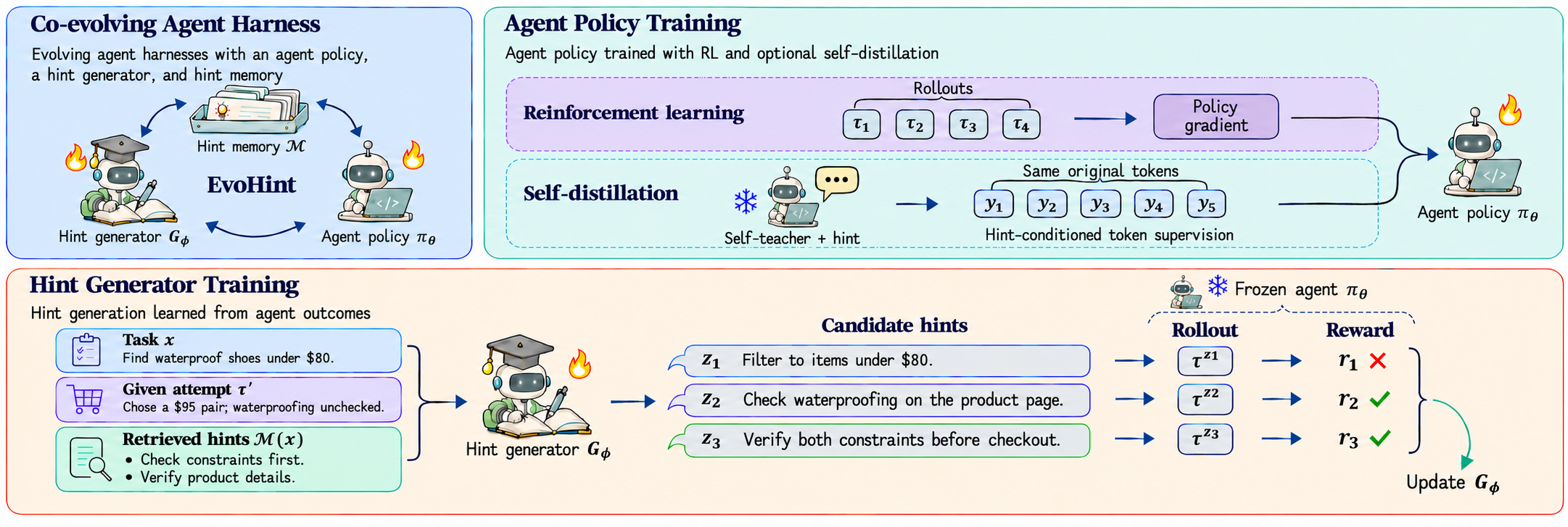}
\caption{\textbf{\evohint{}: agent policy training, hint generator training, and memory.} Generated hints support agent learning with RL and optional on-policy self-distillation. The hint generator conditions on the task, an agent attempt, and retrieved memory. Outcomes from fresh same-task attempts train the generator and select hints for memory. Agent and generator updates alternate, holding the other policy fixed. Flames mark trainable policies; snowflakes mark fixed agent copies. The shopping example, depicted rollout counts, and outcomes are illustrative.}
\label{fig:method}
\end{figure}

Natural-language hints offer a way to turn prior knowledge and experience into guidance for language-model agent training. A retrieved skill can guide the agent's exploration during reinforcement learning (RL)~\citep{sdar,skillrl}. In on-policy self-distillation (OPSD), a hint instead supplies privileged context to a copy of the agent, which re-scores tokens from its original attempt and provides dense supervision for learning without that hint~\citep{zhao2026opsd,sdar,rlsd}. In both settings, the usefulness of the guidance depends on what the agent can already do and where it needs help. This raises a central question: \emph{how should hints adapt as the agent learns?}

In agentic tasks, task-level hints, such as skills retrieved by task similarity, can describe what a task generally requires without addressing the difficulty revealed by a particular attempt. For example, an agent shopping for waterproof shoes under a budget may find relevant products but fail to check their attributes before selecting one; a general search strategy need not address that mistake. The same agent may fail differently on its next attempt, and its needs can change as training progresses. Moreover, a plausible hint is not necessarily useful: it may change the agent's actions or its self-teacher's token scores without improving task success. Adapting hints therefore requires both evidence of the agent's current behavior and feedback on what happens when it follows the guidance.

We argue that hint generation should itself be \emph{learned}. A dedicated generator can observe the agent's attempt, produce guidance tailored to the problems it reveals, and learn from the outcomes of subsequent attempts on the same task. We call this guidance a \emph{reflective hint}. Conditioning on the attempt makes the hint responsive to the current agent, while training on subsequent task returns ties hint generation to the agent's performance. As the policy changes, new attempts and outcomes provide updated feedback for the generator.

An attempt can reveal a mistake without indicating how to correct it. We therefore maintain a persistent memory of hints that proved useful on earlier tasks. Retrieved hints provide examples of effective strategies, which the generator adapts to the current task and attempt. Updating memory from new outcomes preserves useful experience as the agent evolves.

We instantiate this approach in \textbf{\evohint{}} (Figure~\ref{fig:method}). We use \emph{agent harness} to refer to the coupled system of an agent policy, a separately trained hint generator, and persistent hint memory. Fresh agent rollouts under candidate hints provide rewards for generator training and select effective hints for memory updates. The hints in turn support agent learning with GRPO~\citep{grpo} and optional on-policy self-distillation: GRPO learns from rewards on hint-free and hint-conditioned rollouts, while OPSD additionally uses a hint-conditioned copy of the agent to supervise the tokens in its original, hint-free attempt. Alternating agent and generator updates closes the loop: hints guide agent learning, and the changing agent supplies new behavior and outcome feedback for learning hints. The trained agent can then operate without the generator or memory at inference.

We evaluate \evohint{} on Search-QA and WebShop at three model sizes and on six mathematical reasoning benchmarks at two sizes. With RLSD as the agent objective, \evohint{} improves over the RLSD baseline at every evaluated scale. For Qwen3-1.7B, Search-QA average accuracy increases from $40.6\%$ to $43.7\%$, and WebShop Score from $75.2$ to $83.2$; average mathematical reasoning accuracy improves by $1.8$--$3.1$ percentage points across the two sizes. These results use standalone inference.

Further experiments demonstrate compatibility with GRPO and both RLSD and SDAR self-distillation objectives. Ablations show the benefits of attempt conditioning and persistent memory. In the single-run WebShop comparison, the learned generator yields higher agent performance than a GPT-5.5 hint generator, while directly storing its hints remains competitive with using GPT-5.5 to construct memory entries.

\Needspace{5\baselineskip}
Our contributions are threefold.
\begin{itemize}[leftmargin=*]
\item \textbf{Learning adaptive hints.} We formulate hint generation as a learning problem conditioned on the agent's own attempt and optimized using outcomes from subsequent attempts.
\item \textbf{Co-evolving guidance and agents.} We introduce \evohint{}, which combines a learned hint generator with persistent memory and alternates generator and agent updates under RL with optional OPSD.
\item \textbf{Empirical evaluation.} We demonstrate improvements across agentic and mathematical reasoning tasks and model scales, and examine the roles of attempt conditioning, memory, and agent training objectives.
\end{itemize}

\section{Related Work}
\label{sec:related}

\begin{table}[t]
\centering
\caption{\textbf{Comparison of agent policies, hint generators, and memory.}
Hint generators include skill generators and latent-context composers.
A separate generator has parameters distinct from the agent; a trained generator has an explicit generation objective, including SFT, RL, and latent-context optimization.
Evolving memory changes its contents during training, including task-local buffers.}
\label{tab:hint-comparison}
\begingroup
\definecolor{EHgreen}{HTML}{467E78}
\definecolor{EHred}{HTML}{89959B}
\newcommand{\EHyes}{\makebox[1.2em][c]{\textcolor{EHgreen}{\ding{51}}}}
\newcommand{\EHno}{\makebox[1.2em][c]{\textcolor{EHred}{\ding{55}}}}
\definecolor{EHhighlight}{HTML}{EFF6F6}
\fontsize{8.5}{10.2}\selectfont
\setlength{\tabcolsep}{3pt}
\renewcommand{\arraystretch}{1.08}
\begin{tabularx}{\linewidth}{>{\raggedright\arraybackslash}Xccccc}
\toprule
& \textbf{Agent policy}
& \multicolumn{2}{c}{\textbf{Hint generator}}
& \multicolumn{2}{c}{\textbf{Memory}} \\
\cmidrule(lr){2-2}\cmidrule(lr){3-4}\cmidrule(lr){5-6}
\textbf{Method}
& Trained policy
& Separate generator
& Trained generator
& Uses memory
& Evolving memory \\
\midrule
SkillRL~\citep{skillrl}
& \EHyes & \EHyes & \EHno & \EHyes & \EHyes \\
HiLL~\citep{hill}
& \EHyes & \EHyes & \EHyes & \EHno & \EHno \\
Skill-SD~\citep{skillsd}
& \EHyes & \EHyes & \EHno & \EHyes & \EHyes \\
SEED~\citep{seed}
& \EHyes & \EHno & \EHyes & \EHno & \EHno \\
PMD~\citep{pmd}
& \EHyes & \EHyes & \EHno & \EHyes & \EHyes \\
LOPD~\citep{lopd}
& \EHyes & \EHyes & \EHyes & \EHyes & \EHno \\
UCOB~\citep{ucob}
& \EHyes & \EHno & \EHyes & \EHyes & \EHyes \\
EMPO$^2$~\citep{empo2}
& \EHyes & \EHno & \EHno & \EHyes & \EHyes \\
\midrule
\rowcolor{EHhighlight}
\textbf{\evohint{} (ours)}
& \EHyes & \EHyes & \EHyes & \EHyes & \EHyes \\
\bottomrule
\end{tabularx}
\endgroup
\end{table}

\textbf{On-policy (self-)distillation.}
On-policy distillation (OPD) complements outcome-based RL with dense, token-level supervision by having a teacher score tokens sampled from the agent's own policy~\citep{agarwal2024opd}. On-policy self-distillation (OPSD) uses the same model as both teacher and student, conditioned on different contexts~\mbox{\citep{zhao2026opsd}}. Existing methods refine how teacher supervision enters the agent update through gating~\citep{sdar}, advantage reweighting~\citep{rlsd}, return-associated reward shaping~\citep{adrs}, counterfactual credit assignment~\citep{craft}, recursive Bayesian aggregation~\citep{agentopsd}, and joint adaptation of token selection and privileged-information strength~\citep{usd}. The privileged context that conditions the teacher is typically a retrieved skill~\citep{sdar,skillsd}, a summary extracted from on-policy trajectories~\citep{opid}, or a reference solution~\citep{zhao2026opsd}; these approaches differ in when context is constructed and how it is matched to an attempt. \evohint{} learns the hints used to condition the teacher.

\textbf{Learning and evolving teacher conditioning.}
Other methods adapt the teacher or its conditioning during training. RISE~\citep{rise} constructs a synthetic teacher by extrapolating the agent's RL training trajectory in parameter or logit space. VPD~\citep{vpd} trains the teacher via variational EM to better translate textual feedback into a target token distribution. SEED~\citep{seed} trains the policy itself to generate hindsight skills via SFT on outputs from a stronger LLM, so the skill generator co-evolves with the policy. SGSD~\citep{sgsd} validates skill polarity against verifier outcomes, filtering out conditioning that would harm rather than help the agent. \evohint{} learns attempt-conditioned hints through outcome-based RL on subsequent same-task rollouts, adapting the conditioning to the current agent.

\textbf{Skills, memory, and evolving harnesses.}
Skill-Prompt and Skill-GRPO use retrieved skills at inference and during reward-based training, respectively~\citep{sdar,skillrl}. Memory-based methods retain experience across tasks: UCOB~\citep{ucob} maintains a dual-granularity skill memory and trains a skill writer via credit-aware RL; PMD~\citep{pmd} co-evolves a three-level procedural memory with the policy. EMPO$^2$~\citep{empo2} uses policy-generated reflective tips and hybrid on- and off-policy updates, without directly optimizing tip generation from subsequent returns. \evohint{} uses those returns to train a separate hint generator and retains effective hints in memory, supporting both GRPO and OPSD-based agent learning.

Table~\ref{tab:hint-comparison} compares agent training, hint generators, and memory across related methods.

\section{\evohint{}}\label{sec:method}

\evohint{} jointly evolves the three components of its agent harness: an agent policy $\pi_\theta$, a hint generator $G_\phi$, and a persistent memory $\mathcal M$ (Figure~\ref{fig:method}). The generator retrieves experience from memory and adapts it into hints for the agent's current attempt. Outcomes from hint-conditioned attempts train the generator and select memory entries; the hints also guide agent learning.

\subsection{System Overview}
\label{sec:setup}
\label{sec:training}

Let $x\sim\mathcal{D}$ be a task and $\tau$ an attempt generated by the agent policy $\pi_\theta$, with outcome reward $R(\tau)$. An attempt is a generated response to a reasoning task or an interleaved sequence of actions and observations in an interactive task. For the $i$-th attempt $\tau_i$, let $y_{i,t}$ denote its $t$-th response token and $s_{i,t}$ the preceding context, including environment observations when applicable. Training losses are computed only on generated response tokens, with sampled contexts and responses held fixed during each optimizer update. We use $\operatorname{Agg}_{i,t}$ to denote masked empirical aggregation over these tokens. Appendix~\ref{app:policy-optimization} defines the policy-gradient loss used below.

The \emph{agent policy} $\pi_\theta$ generates both hint-free and hint-conditioned attempts. The \emph{hint generator} $G_\phi$, parameterized separately from the agent, takes a task, a hint-free attempt, and retrieved memory as input and produces a reflective hint. Fresh attempts conditioned on candidate hints provide feedback for generator training and memory updates, and can also be used for reward-based agent training. When self-distillation is used, a detached copy of the agent additionally scores the original hint-free response tokens under the hint-conditioned context. This \emph{self-teacher} shares the agent's sampling-time parameters and receives no gradients; it is distinct from the hint generator.

\textbf{Training loop.}
\evohint{} alternates agent and generator updates, holding the other policy fixed. Each iteration begins with hint-free agent attempts. The generator uses these attempts and retrieved memory to propose candidate hints, which are evaluated through fresh agent attempts on the same task. The resulting outcome feedback trains the generator and updates memory; hint-conditioned attempts can also be reused for reward-based agent learning. When self-distillation is used, the generator additionally provides attempt-specific hints for teacher scoring. Algorithm~\ref{alg:evohint} summarizes the procedure; Section~\ref{sec:agent} describes the update schedule when hint-conditioned attempts are reused.

\textbf{Inference.}
\evohint{} supports two deployment modes. In the \emph{standalone} mode, the agent answers test tasks from the prompt alone, and the hint generator, teacher, and memory are discarded. In the \emph{memory-retrieval} mode, the memory is frozen at the end of training: for each test task, the most similar stored hint is retrieved and prepended to the prompt, reusing effective hints accumulated during training without requiring the generator.

\subsection{Persistent Hint Memory}
\label{sec:memory}

The persistent memory $\mathcal{M}$ stores outcome-selected hints and supplies them as context to the hint generator. For a task $x$, retrieval returns
\begin{align}
    \mathcal{M}(x) &= \operatorname{Retrieve}(\mathcal{M}, x),
    \label{eq:retrieval}
\end{align}
the (at most $k$) entries whose embeddings have the highest positive cosine similarity to the task embedding. Retrieved entries are ordered by similarity. We use $k=3$ and a capacity of $C=300$ entries shared across all tasks.

Memory writes reuse the hint-conditioned agent rollouts and outcome scores collected during hint-generator training (Section~\ref{sec:hint-training}). Hints that pass the outcome-based acceptance rule are stored without additional agent rollouts or outcome evaluations. Each accepted hint is compared with the stored entries by embedding cosine similarity. If its nearest entry exceeds a duplicate threshold of $0.85$ (fixed across tasks), the hint reinforces that entry instead of being inserted as a duplicate; otherwise, it is stored as a new entry. At capacity, insertion evicts the entry with the lowest retention value among those not protected by the age-grace rule, falling back to all entries if every entry is protected.

An entry's retention value is $v=n_{\mathrm{helped}}/(n_{\mathrm{retrieved}}+\epsilon)$, where $\epsilon>0$ is a smoothing constant. The counter $n_{\mathrm{retrieved}}$ increments whenever the entry is retrieved; $n_{\mathrm{helped}}$ starts at one and increments whenever a newly accepted hint reinforces the entry. Retention thus measures how often an entry is reinforced by outcome-validated hints relative to how often it is retrieved. Algorithm~\ref{alg:memory-update} specifies the full write and eviction procedure.

\subsection{Hint Generator Update}
\label{sec:hint-training}

The generator is trained to maximize the expected task return of the agent when it attempts a task with the generated hint. For a fixed agent $\theta$ and memory $\mathcal{M}$, the objective is
\begin{align}
    Q_{\theta,\mathcal{M}}(\phi) &= \mathbb{E}_{x\sim\mathcal{D},\,\tau'\sim\pi_\theta(\cdot\mid x),\,z \sim G_\phi(\cdot \mid \mathcal{M}(x),\, x,\, \tau')} \mathbb{E}_{\tau \sim \pi_\theta(\cdot \mid x,\, z)}\bigl[R(\tau)\bigr],
    \label{eq:outcome}
\end{align}
where $\tau'$ is an agent attempt used to form the hint and $\tau$ is a fresh attempt under the generated hint $z$. For each generator update, we select one hint-free attempt $\tau'$ per task and sample $H$ candidate hints $\{z_g\}_{g=1}^{H}$ conditioned on that attempt. For each $z_g$, the agent makes $K$ fresh attempts $\tau^{z_g,j} \sim \pi_\theta(\cdot \mid x, z_g)$, which are evaluated by the verifier or environment. The hint score and within-task advantage are
\begin{equation}\textstyle
    \widehat{r}_g = \frac{1}{K}\sum_{j=1}^K R(\tau^{z_g,j}), \qquad
    A_g^G = \frac{\widehat{r}_g - \bar{r}_x}{\max(\sigma_x, 10^{-6})},
    \label{eq:hint-reward}
\end{equation}
where $\bar{r}_x$ and $\sigma_x$ are the mean and sample standard deviation of $\{\widehat{r}_g\}_{g=1}^{H}$ for task $x$. Following GRPO~\citep{grpo}, the advantage is broadcast to all tokens of the generated hint, and $\phi$ is updated with the clipped policy-gradient loss $\mathcal{L}_G = \mathcal{L}_{\mathrm{PG}}(\phi; A^G)$. The agent and generator parameters remain fixed while these attempts are collected.

\subsection{Agent Policy Update}
\label{sec:agent}

The agent can learn from hint-conditioned rollouts using task rewards alone or combine reward-based learning with on-policy self-distillation. The generator parameters and retrieved memory remain fixed during each agent update.

\textbf{Agent objective.}
Let $\mathcal P$ be a batch of hint-free attempts and $\mathcal R$ a batch of fresh hint-conditioned attempts, with fixed reward-derived advantages $A^{\mathcal P}$ and $A^{\mathcal R}$. For each rollout, the policy-gradient loss uses the context under which it was sampled: $s_{i,t}$ for hint-free tokens and $(s_{i,t},z_i)$ for hint-conditioned tokens. In particular, a hint must remain in both the current-policy and sampling-policy probabilities when optimizing a hint-conditioned rollout. The agent loss is
\begin{equation}
    \mathcal L_{\mathrm{agent}}(\theta)
    =\operatorname{Combine}\!\left(
      \mathcal U(\theta;\mathcal P),\,
      \mathcal L_{\mathrm{PG}}^{\mathcal R}(\theta;A^{\mathcal R})
    \right),
    \label{eq:agent-update-general}
\end{equation}
where $\mathcal U$ is the chosen update on hint-free trajectories and $\mathcal L_{\mathrm{PG}}^{\mathcal R}$ denotes the clipped policy-gradient loss restricted to hint-conditioned trajectories (Appendix~\ref{app:policy-optimization}). $\operatorname{Combine}$ applies masked empirical aggregation to valid response tokens from both trajectory batches. An empty hint-conditioned batch contributes no loss. Hints remain fixed during the agent update.

\textbf{GRPO: learning from hint-conditioned rollouts.}
For reward-only GRPO, $\mathcal U(\theta;\mathcal P)=\mathcal L_{\mathrm{PG}}^{\mathcal P}(\theta;A^{\mathcal P})$. Both hint-free and hint-conditioned trajectories therefore use ordinary outcome-based policy optimization, with no self-teacher or distillation term. The hints influence learning through the trajectories the agent explores and the rewards those trajectories receive. GRPO + \evohint{} includes a nonempty hint-conditioned batch $\mathcal R$; the same-task rollouts collected to evaluate candidate hints can be reused for this purpose.

\textbf{OPSD: hint-conditioned self-distillation.}
For an OPSD-based update, each hint-free attempt additionally receives a reflective hint conditioned on the task, that attempt, and retrieved memory. A detached copy of the sampling-time agent re-scores the original hint-free tokens with this hint. Its scores modify $\mathcal U$: SDAR adds gated token-level supervision to the reward loss, whereas RLSD reweights reward advantages using teacher scores. Hint-conditioned trajectories still use the ordinary policy-gradient term in Eq.~(\ref{eq:agent-update-general}). Appendix~\ref{app:agent-objectives} gives both instantiations and their hyperparameters, and Appendix~\ref{app:algorithm-agent} gives the update procedures.

All three agent objectives use the same generator objective in Eq.~(\ref{eq:outcome}).

\textbf{Update scheduling.}
With rollout reuse, generator evaluation precedes the agent optimizer step so the retained hint-conditioned attempts can join its training batch, preserving their sampling-time probabilities and hint contexts. GRPO + \evohint{} uses hint-conditioned rollouts for its reward-only agent update and therefore follows the reuse schedule. For OPSD-based training without hint-conditioned rollout reuse, the agent optimizer step precedes generator evaluation (Algorithm~\ref{alg:evohint}).

\begin{table}[!t]
\centering
\caption{\textbf{Agent benchmark results.} Search-QA accuracy (\%), WebShop Score (0--100), and WebShop accuracy (\%); higher is better. Within each model block, reported results from \citet{sdar} appear above the divider; our results below report mean $\pm$ standard deviation over three runs.
\textbf{Bold} marks the best mean among our results for each model, including ties; $^{*}$ denotes skill retrieval at inference.}
\label{tab:main-agent}
\begingroup
\definecolor{OursBand}{HTML}{EFF6F6}
\definecolor{TableMuted}{HTML}{52616B}
\definecolor{TableHeading}{HTML}{284957}
\newcommand{\modelname}[1]{{\color{TableHeading}\fontsize{9}{10.5}\selectfont\bfseries #1}}
\newcommand{\resultplain}[1]{\makebox[36pt][c]{#1}}
\newcommand{\resultstd}[2]{\makebox[36pt][l]{\hspace{10.5pt}\makebox[15pt][c]{#1}{\color{TableMuted}\fontsize{5.5}{6.5}\selectfont\ensuremath{\pm}#2}}}
\fontsize{8.5}{10.2}\selectfont
\setlength{\tabcolsep}{1.4pt}
\renewcommand{\arraystretch}{1.03}
\let\input\tablerows
\begin{tabularx}{\linewidth}{l*{10}{>{\centering\arraybackslash}X}}
\toprule
 & \multicolumn{8}{c}{\textbf{Search-QA}} & \multicolumn{2}{c}{\textbf{WebShop}} \\
\cmidrule(lr){2-9}\cmidrule(lr){10-11}
\textbf{Method} & NQ & TriviaQA & PopQA & HotpotQA & 2Wiki & MuSiQue & Bambo. & \textbf{Avg.} & Score & Acc. \\
\midrule
\multicolumn{11}{l}{\modelname{Qwen3-1.7B}} \\
GRPO & \resultplain{40.0} & \resultplain{58.9} & \resultplain{43.5} & \resultplain{35.4} & \resultplain{30.3} & \resultplain{12.0} & \resultplain{65.7} & \resultplain{40.8} & \resultplain{67.3} & \resultplain{38.3} \\
Skill-GRPO & \resultplain{39.2} & \resultplain{58.6} & \resultplain{43.9} & \resultplain{35.2} & \resultplain{28.2} & \resultplain{11.5} & \resultplain{66.1} & \resultplain{40.4} & \resultplain{73.4} & \resultplain{46.1} \\
Skill-GRPO$^{*}$ & \resultplain{38.0} & \resultplain{58.4} & \resultplain{43.9} & \resultplain{36.3} & \resultplain{29.0} & \resultplain{12.5} & \resultplain{66.9} & \resultplain{40.7} & \resultplain{80.4} & \resultplain{50.0} \\
GRPO+OPSD & \resultplain{40.7} & \resultplain{58.9} & \resultplain{45.0} & \resultplain{37.0} & \resultplain{34.6} & \resultplain{13.3} & \resultplain{65.7} & \resultplain{42.2} & \resultplain{70.7} & \resultplain{38.3} \\
Skill-SD & \resultplain{39.1} & \resultplain{57.5} & \resultplain{45.4} & \resultplain{34.8} & \resultplain{34.1} & \resultplain{10.7} & \resultplain{64.1} & \resultplain{40.8} & \resultplain{81.8} & \resultplain{53.9} \\
\cmidrule(lr){1-11}
RLSD & \resultstd{38.8}{0.3} & \resultstd{57.9}{0.8} & \resultstd{43.8}{1.2} & \resultstd{35.1}{0.8} & \resultstd{31.6}{3.5} & \resultstd{11.4}{0.2} & \resultstd{65.5}{0.3} & \resultstd{40.6}{0.0} & \resultstd{75.2}{1.2} & \resultstd{57.0}{0.7} \\
SDAR & \resultstd{41.5}{2.5} & \resultstd{58.1}{1.1} & \resultstd{45.1}{0.3} & \resultstd{35.8}{0.1} & \resultstd{34.6}{1.3} & \resultstd{\textbf{13.1}}{0.7} & \resultstd{65.1}{0.0} & \resultstd{41.9}{0.0} & \resultstd{77.0}{0.4} & \resultstd{58.8}{0.4} \\
\rowcolor{OursBand}
\textbf{\evohint{} (ours)} & \resultstd{\textbf{43.0}}{0.7} & \resultstd{\textbf{60.3}}{0.5} & \resultstd{\textbf{47.2}}{0.1} & \resultstd{\textbf{38.1}}{0.1} & \resultstd{\textbf{36.7}}{0.6} & \resultstd{13.0}{0.3} & \resultstd{\textbf{67.7}}{1.1} & \resultstd{\textbf{43.7}}{0.1} & \resultstd{\textbf{83.2}}{2.4} & \resultstd{\textbf{62.6}}{0.6} \\
\addlinespace[3pt]
\multicolumn{11}{l}{\modelname{Qwen2.5-3B-Instruct}} \\
GRPO & \resultplain{39.3} & \resultplain{60.6} & \resultplain{41.1} & \resultplain{37.4} & \resultplain{34.6} & \resultplain{15.4} & \resultplain{26.4} & \resultplain{36.4} & \resultplain{79.8} & \resultplain{63.3} \\
Skill-GRPO & \resultplain{43.5} & \resultplain{58.8} & \resultplain{43.0} & \resultplain{36.8} & \resultplain{32.2} & \resultplain{11.7} & \resultplain{12.5} & \resultplain{34.1} & \resultplain{77.3} & \resultplain{60.9} \\
Skill-GRPO$^{*}$ & \resultplain{44.3} & \resultplain{59.6} & \resultplain{44.3} & \resultplain{39.0} & \resultplain{36.1} & \resultplain{14.5} & \resultplain{14.9} & \resultplain{36.1} & \resultplain{76.3} & \resultplain{66.4} \\
GRPO+OPSD & \resultplain{44.9} & \resultplain{61.2} & \resultplain{45.2} & \resultplain{40.4} & \resultplain{38.5} & \resultplain{16.0} & \resultplain{66.1} & \resultplain{44.6} & \resultplain{77.8} & \resultplain{66.4} \\
Skill-SD & \resultplain{44.4} & \resultplain{60.4} & \resultplain{44.0} & \resultplain{39.5} & \resultplain{40.4} & \resultplain{15.4} & \resultplain{64.9} & \resultplain{44.1} & \resultplain{75.9} & \resultplain{64.0} \\
\cmidrule(lr){1-11}
RLSD & \resultstd{41.6}{0.6} & \resultstd{58.6}{0.1} & \resultstd{42.3}{0.7} & \resultstd{\textbf{40.1}}{0.4} & \resultstd{40.1}{1.8} & \resultstd{\textbf{16.3}}{0.8} & \resultstd{\textbf{67.0}}{0.2} & \resultstd{43.7}{0.4} & \resultstd{84.0}{1.2} & \resultstd{66.6}{0.8} \\
SDAR & \resultstd{44.5}{0.4} & \resultstd{58.0}{0.1} & \resultstd{43.6}{1.1} & \resultstd{38.9}{0.4} & \resultstd{36.3}{0.1} & \resultstd{15.8}{0.1} & \resultstd{66.5}{0.5} & \resultstd{43.4}{0.1} & \resultstd{84.8}{1.6} & \resultstd{67.6}{0.9} \\
\rowcolor{OursBand}
\textbf{\evohint{} (ours)} & \resultstd{\textbf{44.7}}{0.1} & \resultstd{\textbf{61.1}}{0.1} & \resultstd{\textbf{45.7}}{0.5} & \resultstd{39.1}{0.1} & \resultstd{\textbf{40.2}}{0.1} & \resultstd{14.6}{0.4} & \resultstd{\textbf{67.0}}{0.1} & \resultstd{\textbf{44.6}}{0.1} & \resultstd{\textbf{86.6}}{1.0} & \resultstd{\textbf{69.0}}{0.6} \\
\addlinespace[3pt]
\multicolumn{11}{l}{\modelname{Qwen2.5-7B-Instruct}} \\
GRPO & \resultplain{45.1} & \resultplain{63.7} & \resultplain{44.0} & \resultplain{43.6} & \resultplain{43.2} & \resultplain{16.8} & \resultplain{37.6} & \resultplain{42.0} & \resultplain{80.9} & \resultplain{72.6} \\
Skill-GRPO & \resultplain{45.2} & \resultplain{63.7} & \resultplain{45.7} & \resultplain{43.1} & \resultplain{43.3} & \resultplain{19.6} & \resultplain{21.4} & \resultplain{40.3} & \resultplain{80.4} & \resultplain{71.9} \\
Skill-GRPO$^{*}$ & \resultplain{44.8} & \resultplain{63.0} & \resultplain{45.1} & \resultplain{43.7} & \resultplain{43.7} & \resultplain{20.5} & \resultplain{71.4} & \resultplain{47.5} & \resultplain{87.0} & \resultplain{81.2} \\
GRPO+OPSD & \resultplain{47.3} & \resultplain{64.5} & \resultplain{46.9} & \resultplain{43.8} & \resultplain{39.3} & \resultplain{18.0} & \resultplain{69.4} & \resultplain{47.0} & \resultplain{86.8} & \resultplain{76.5} \\
Skill-SD & \resultplain{47.1} & \resultplain{64.5} & \resultplain{47.8} & \resultplain{44.2} & \resultplain{42.1} & \resultplain{20.2} & \resultplain{69.0} & \resultplain{47.8} & \resultplain{86.1} & \resultplain{76.5} \\
\cmidrule(lr){1-11}
RLSD & \resultstd{46.1}{0.6} & \resultstd{63.6}{0.9} & \resultstd{43.9}{0.8} & \resultstd{44.7}{0.9} & \resultstd{48.6}{0.3} & \resultstd{21.2}{0.3} & \resultstd{72.9}{0.1} & \resultstd{48.7}{0.3} & \resultstd{87.5}{0.1} & \resultstd{77.6}{0.4} \\
SDAR & \resultstd{45.6}{1.1} & \resultstd{63.4}{0.2} & \resultstd{48.2}{0.1} & \resultstd{43.5}{0.4} & \resultstd{48.7}{0.4} & \resultstd{19.4}{0.3} & \resultstd{73.2}{0.2} & \resultstd{48.9}{0.2} & \resultstd{89.2}{0.2} & \resultstd{\textbf{82.1}}{0.6} \\
\rowcolor{OursBand}
\textbf{\evohint{} (ours)} & \resultstd{\textbf{47.4}}{0.3} & \resultstd{\textbf{64.0}}{0.3} & \resultstd{\textbf{49.1}}{0.1} & \resultstd{\textbf{45.6}}{0.1} & \resultstd{\textbf{49.1}}{0.1} & \resultstd{\textbf{21.4}}{0.1} & \resultstd{\textbf{73.4}}{0.3} & \resultstd{\textbf{50.0}}{0.0} & \resultstd{\textbf{91.0}}{0.2} & \resultstd{80.7}{1.0} \\

\bottomrule
\end{tabularx}
\endgroup
\end{table}

\section{Experiments}
\label{sec:exp}

\subsection{Experimental Setup}
\label{sec:exp-setup}

\begin{table}[tp]
\centering
\caption{\textbf{Mathematical reasoning.} Accuracy (\%; higher is better)
on six benchmarks.}
\label{tab:main-math}
\begingroup
\definecolor{OursBand}{HTML}{EFF6F6}
\definecolor{TableHeading}{HTML}{284957}
\newcommand{\modelname}[1]{{\color{TableHeading}\fontsize{9}{10.5}\selectfont\bfseries #1}}
\fontsize{9}{10.5}\selectfont
\setlength{\tabcolsep}{2.5pt}
\renewcommand{\arraystretch}{1.03}
\let\input\tablerows
\begin{tabularx}{\linewidth}{l*{7}{>{\centering\arraybackslash}X}}
\toprule
\textbf{Method} & MATH500 & AIME24 & AIME25 & AMC23 & Minerva & OlyBench & \textbf{Avg.} \\
\midrule
\multicolumn{8}{l}{\modelname{Qwen3-8B}} \\
Base & 73.2 & 27.1 & 23.1 & 66.1 & 21.1 & 48.6 & 43.2 \\
GRPO & 83.8 & 54.4 & 42.9 & 89.4 & 31.5 & 57.9 & 60.0 \\
GRPO+SDPO & 83.2 & 42.3 & 32.7 & 84.4 & 30.6 & 62.5 & 55.9 \\
SDAR & \textbf{84.5} & 50.2 & 38.3 & 89.4 & 31.2 & \textbf{64.7} & 59.7 \\
RLSD & 83.0 & 53.1 & 40.0 & 90.6 & 31.3 & 60.5 & 59.8 \\
\rowcolor{OursBand}
\textbf{\evohint{} (ours)} & 84.2 & \textbf{55.1} & \textbf{43.6} & \textbf{91.2} & \textbf{32.3} & 63.0 & \textbf{61.6} \\
\midrule
\multicolumn{8}{l}{\modelname{Qwen3-1.7B}} \\
Base & 64.6 & 11.5 & 12.1 & 41.9 & 17.6 & 40.3 & 31.3 \\
GRPO & 75.6 & \textbf{30.0} & 26.3 & 65.6 & 23.9 & 51.1 & 45.4 \\
GRPO+SDPO & 76.0 & 21.5 & 23.1 & 65.0 & 23.1 & 50.3 & 43.2 \\
SDAR & 75.0 & 26.0 & 26.0 & \textbf{71.3} & 23.6 & 50.8 & 45.5 \\
RLSD & 75.3 & 26.7 & 25.2 & 59.4 & 23.0 & 49.8 & 43.2 \\
\rowcolor{OursBand}
\textbf{\evohint{} (ours)} & \textbf{76.6} & 27.8 & \textbf{29.2} & 66.2 & \textbf{25.2} & \textbf{52.8} & \textbf{46.3} \\

\bottomrule
\end{tabularx}
\endgroup
\end{table}

\textbf{Benchmarks.}
We evaluate \evohint{} on two multi-turn agentic benchmarks and six mathematical reasoning benchmarks. \textit{Search-based QA}~\citep{sdar} covers seven search-augmented datasets: NQ, TriviaQA, PopQA, HotpotQA, 2WikiMultiHopQA, MuSiQue, and Bamboogle. Following \citet{sdar,gigpo}, we train on NQ and HotpotQA and evaluate across all seven; we report per-dataset accuracy and the unweighted seven-dataset average. \textit{WebShop}~\citep{webshop} is a web-based product-selection environment; we train on 1000 tasks and evaluate on a fixed 500-task held-out set, reporting graded task Score and success rate (Acc.). For \textit{mathematical reasoning}, we train on DAPOMath~\citep{yu2025dapo} and evaluate on MATH500, AIME24, AIME25, AMC23, Minerva, and OlympiadBench, reporting per-benchmark accuracy and the unweighted six-benchmark average.

\textbf{Models and initialization.}
For agentic tasks, we use Qwen2.5-3B-Instruct, Qwen2.5-7B-Instruct, and Qwen3-1.7B; for mathematical reasoning, we use Qwen3-1.7B and Qwen3-8B. The hint generator uses the same model variant and size as the agent, with independently trained parameters. Main-table results use \evohint{} with the RLSD agent objective. For agentic tasks, hint memory is initialized with the SkillBank from SkillRL~\citep{skillrl}; for mathematical reasoning, it is initialized empty. In both cases, memory is updated throughout training as effective hints are accumulated. Unless otherwise noted, the agent is evaluated in standalone mode (without hints or memory during inference).

\textbf{Agentic baseline conditioning.}
The RLSD and SDAR baselines condition their self-teacher on the original task together with general and task-specific skills from a fixed SkillBank. Skills are selected using task metadata or prompt keywords; the teacher scores the agent's original hint-free response tokens. The skill library remains unchanged during training, and neither baseline uses a learned hint generator.

\textbf{Mathematical reasoning conditioning.}
The RLSD and SDAR baselines use successful agent rollouts as privileged teacher context. When a task has no successful rollout, its distillation term is skipped and only the RL objective is used. Neither these baseline teachers nor the \evohint{} hint generator receives reference solutions.

\subsection{Main Results}
\label{sec:main-results}

\textbf{Agentic tasks.}
\evohint{} improves over RLSD at all three model sizes on Search-QA and WebShop (Table~\ref{tab:main-agent}), achieving the highest WebShop Score among listed methods at each size. Gains over RLSD are largest for Qwen3-1.7B: Search-QA accuracy rises from $40.6\%$ to $43.7\%$, WebShop Score from $75.2$ to $83.2$, and WebShop accuracy from $57.0\%$ to $62.6\%$. \evohint{} leads or ties RLSD on most individual Search-QA datasets; at 1.7B and 7B, it improves all seven and achieves the highest average among listed methods. Both SDAR ($82.1\%$) and Skill-GRPO$^{*}$ ($81.2\%$) have higher WebShop accuracy than \evohint{} ($80.7\%$) at 7B, while \evohint{} ties GRPO+OPSD for the highest Search-QA average at 3B.

\textbf{Mathematical reasoning.}
\evohint{} achieves the highest six-benchmark average at both sizes: $46.3\%$ for Qwen3-1.7B and $61.6\%$ for Qwen3-8B (Table~\ref{tab:main-math}), exceeding RLSD by $3.1$ and $1.8$ percentage points. It improves over RLSD on all six benchmarks and leads the listed methods on four at each size. At 1.7B, the largest gains over RLSD occur on AMC23 ($+6.8$ points) and AIME25 ($+4.0$); at 8B, they occur on AIME25 ($+3.6$) and OlympiadBench ($+2.5$).

\section{Ablation Studies}
\label{sec:ablations}
We examine the hint generator and memory, memory retrieval at inference, attempt conditioning, and compatibility across agent training objectives. Tables~\ref{tab:guidance-provider-ablation}--\ref{tab:hint-conditioning} and Figure~\ref{fig:objective-ablation} report single-run results, whereas Table~\ref{tab:main-agent} reports means and standard deviations over three runs.

\subsection{Component Analysis}
\label{sec:coevolution-ablation}
\label{sec:memory-policy-ablation}
\evohint{} consists of an agent policy, a learnable hint generator, and a persistent memory that stores effective hints. We examine the contributions of the learned generator and memory to agent learning, and whether a separate model is needed to construct memory entries. Table~\ref{tab:guidance-provider-ablation} compares full \evohint{} with the corresponding variants using Qwen3-1.7B and the RLSD agent objective on Search-QA and WebShop; RLSD alone provides a baseline.
\begin{table}[!htb]
\centering
\caption{\textbf{Component analysis.} Qwen3-1.7B with RLSD on Search-QA and WebShop. Accuracies are percentages; WebShop Score is on a 0--100 scale. The shaded row is the full \evohint{} configuration.}
\label{tab:guidance-provider-ablation}
\begingroup
\definecolor{OursBand}{HTML}{EFF6F6}
\fontsize{8}{9.6}\selectfont
\setlength{\tabcolsep}{2pt}
\renewcommand{\arraystretch}{1.18}
\begin{tabularx}{\linewidth}{@{}p{3.7cm}*{10}{>{\raggedleft\arraybackslash}X}@{}}
\toprule
 & \multicolumn{8}{c}{\textbf{Search-QA}} & \multicolumn{2}{c}{\textbf{WebShop}} \\
\cmidrule(lr){2-9}\cmidrule(l){10-11}
\textbf{Configuration} & NQ & Trivia & PopQA & Hotpot & 2Wiki & MuS. & Bam. & Avg. & Score & Acc. \\
\midrule
RLSD baseline & 38.6 & 57.3 & 43.0 & 34.5 & 34.1 & 11.5 & 65.3 & 40.6 & 75.8 & 56.8 \\
\midrule
\rowcolor{OursBand}
\textbf{\evohint{} (full)} & \textbf{43.6} & \textbf{60.8} & \textbf{47.2} & 38.0 & 36.0 & 12.8 & \textbf{66.5} & 43.6 & 85.6 & 63.2 \\
\addlinespace[2pt]
\quad w/ GPT-5.5 hint generator & 40.9 & 58.7 & 44.8 & 37.9 & 36.3 & 13.2 & 65.6 & 42.5 & 80.2 & 60.4 \\
\quad w/o memory & 38.2 & 57.0 & 43.2 & 34.6 & 34.6 & 11.4 & 65.6 & 40.7 & 77.2 & 58.6 \\
\quad w/ GPT-5.5 memory entries & 42.2 & 58.5 & 41.7 & \textbf{40.3} & \textbf{40.8} & \textbf{16.6} & 66.3 & \textbf{43.8} & \textbf{85.8} & \textbf{64.6} \\
\bottomrule
\end{tabularx}
\endgroup
\end{table}

\textbf{Learned hint generation.}
We replace the learned hint generator with GPT-5.5 while continuing to store generated hints directly in memory. This substitution lowers the agent's WebShop Score by $5.4$ points and accuracy by $2.8$ percentage points. Search-QA average accuracy drops from $43.6\%$ to $42.5\%$. The learned generator yields higher agent accuracy on five of seven datasets; GPT-5.5 hints yield slightly higher accuracy on 2Wiki and MuSiQue.

\textbf{Persistent memory.}
We disable memory retrieval and storage while retaining the learned hint generator. Search-QA average accuracy falls from $43.6\%$ to $40.7\%$, WebShop Score from $85.6$ to $77.2$, and WebShop accuracy from $63.2\%$ to $58.6\%$.

\textbf{Memory construction.}
Keeping the learned hint generator, we use GPT-5.5 to create memory entries instead of directly storing the generator's output. WebShop Score increases by $0.2$ points and accuracy by $1.4$ percentage points. Search-QA average accuracy rises from $43.6\%$ to $43.8\%$, with gains on HotpotQA, 2Wiki, and MuSiQue offset by lower accuracy on the other four datasets. Direct reuse therefore remains competitive while avoiding a separate call to generate each entry.

\par\WFclear
\FloatBarrier
\subsection{Memory at Inference}
\label{sec:inference-ablation}
Table~\ref{tab:inference-modes} compares the same trained agent with and without frozen-memory retrieval at inference. Both settings use persistent memory during training; only its use at inference changes. On WebShop, retrieval improves Score by $1.6$ points to $87.2$ and accuracy by $3.6$ points to $66.8\%$. On Search-QA, average accuracy drops from $43.6\%$ to $41.3\%$, with six of seven datasets declining.
\begin{table}[!htb]
\centering
\caption{\textbf{Memory retrieval at inference.} Qwen3-1.7B with RLSD on Search-QA and WebShop. Accuracies are percentages; WebShop Score is on a 0--100 scale.}
\label{tab:inference-modes}
\begingroup
\fontsize{8.5}{10.2}\selectfont
\setlength{\tabcolsep}{1.4pt}
\renewcommand{\arraystretch}{1.08}
\definecolor{OursBand}{HTML}{EFF6F6}
\begin{tabularx}{\linewidth}{l*{10}{>{\centering\arraybackslash}X}}
\toprule
 & \multicolumn{8}{c}{\textbf{Search-QA}} & \multicolumn{2}{c}{\textbf{WebShop}} \\
\cmidrule(lr){2-9}\cmidrule(lr){10-11}
\textbf{Inference mode} & NQ & TriviaQA & PopQA & HotpotQA & 2Wiki & MuSiQue & Bambo. & \textbf{Avg.} & Score & Acc. \\
\midrule
\rowcolor{OursBand}
Standalone & \textbf{43.6} & \textbf{60.8} & \textbf{47.2} & \textbf{38.0} & \textbf{36.0} & 12.8 & \textbf{66.5} & \textbf{43.6} & 85.6 & 63.2 \\
Memory retrieval & 39.6 & 57.3 & 42.4 & 36.5 & 35.4 & \textbf{12.9} & 65.3 & 41.3 & \textbf{87.2} & \textbf{66.8} \\
\bottomrule
\end{tabularx}
\endgroup
\end{table}

One possible explanation is that WebShop tasks share reusable procedural patterns, such as checking product attributes before purchase. Search-QA depends more on question-specific evidence; embedding similarity may retrieve a hint whose factual assumptions or search direction do not fit the current question.

\Needspace{4\baselineskip}
\subsection{Conditioning Hints on Agent Attempts}
\label{sec:guidance-ablation}
\label{sec:hint-conditioning}
Reflective hints use the task, an agent attempt, and retrieved memory; proactive hints omit the attempt. Table~\ref{tab:hint-conditioning} compares three configurations: reflective hints in both update stages (our main method), proactive hints in both stages, and reflective hints for generator learning with proactive hints for agent learning. All three use Qwen3-1.7B on WebShop with the RLSD agent objective, persistent memory, and direct hint reuse for memory creation. The mixed configuration lets us assess the incremental effect of adding attempt conditioning to generator learning and then to teacher scoring.
\begin{table}[!htb]
\centering
\begin{minipage}{0.78\linewidth}
\caption{\textbf{Attempt conditioning across update stages.} \mbox{Qwen3-1.7B} on WebShop: Score (0--100) and accuracy (\%).}
\label{tab:hint-conditioning}
\begingroup
\definecolor{OursBand}{HTML}{EFF6F6}
\fontsize{8.5}{10.2}\selectfont
\setlength{\tabcolsep}{2.5pt}
\renewcommand{\arraystretch}{1.08}
\begin{tabularx}{\linewidth}{*{2}{>{\raggedright\arraybackslash}X}*{2}{>{\centering\arraybackslash}X}}
\toprule
Generator update & Agent update & Score & Acc. \\
\midrule
\multicolumn{2}{l}{RLSD baseline} & 75.8 & 56.8 \\
\midrule
\rowcolor{OursBand}
Reflective & Reflective (main) & \textbf{85.6} & \textbf{63.2} \\
Proactive & Proactive & 74.8 & 57.6 \\
Reflective & Proactive & 78.2 & 59.2 \\
\bottomrule
\end{tabularx}
\endgroup
\end{minipage}
\end{table}

Proactive hints in both stages perform similarly to RLSD (Table~\ref{tab:hint-conditioning}). Adding attempt conditioning to generator learning improves Score by $3.4$ points and accuracy by $1.6$ percentage points. Extending it to teacher scoring yields a further $7.4$ Score points and $4.0$ percentage points, reaching $85.6$ Score and $63.2\%$ accuracy.

\subsection{Compatibility across Training Objectives}
\label{sec:objective-ablation}
\evohint{} supports both GRPO and OPSD through the shared update interface in Section~\ref{sec:agent}. We examine reward-only training and two self-distillation objectives below.

\textbf{GRPO compatibility.}
Table~\ref{tab:grpo-compatibility} evaluates GRPO + \evohint{} without self-distillation at 3B and 1.7B. GRPO + \evohint{} exceeds the Skill-GRPO results reported by \citet{sdar} on all three metrics at both scales. Compared with GRPO, WebShop Score / accuracy increase by $0.3/3.7$ points at 3B and $14.8/14.1$ points at 1.7B; Search-QA accuracy rises from $36.4\%$ to $36.7\%$ at 3B and changes from $40.8\%$ to $40.7\%$ at 1.7B.
\begingroup
\setlength{\intextsep}{6pt}
\begin{table}[H]
\centering
\begin{minipage}{0.78\linewidth}
\caption{\textbf{GRPO compatibility across model scales.} Search-QA average accuracy (QA, \%), WebShop Score (0--100), and accuracy (Acc., \%). $^{*}$ denotes skill retrieval at inference.}
\label{tab:grpo-compatibility}
\begingroup
\definecolor{OursBand}{HTML}{EFF6F6}
\fontsize{9}{10.8}\selectfont
\setlength{\tabcolsep}{3pt}
\renewcommand{\arraystretch}{1.15}
\let\input\tablerows
\begin{tabularx}{\linewidth}{@{}l*{6}{>{\raggedleft\arraybackslash}X}@{}}
\toprule
 & \multicolumn{3}{c}{\textbf{Qwen2.5-3B}} & \multicolumn{3}{c}{\textbf{Qwen3-1.7B}} \\
\cmidrule(lr){2-4}\cmidrule(l){5-7}
Method & QA & Score & Acc. & QA & Score & Acc. \\
\midrule
GRPO & 36.4 & 79.8 & 63.3 & 40.8 & 67.3 & 38.3 \\
Skill-GRPO & 34.1 & 77.3 & 60.9 & 40.4 & 73.4 & 46.1 \\
Skill-GRPO$^{*}$ & 36.1 & 76.3 & 66.4 & 40.7 & 80.4 & 50.0 \\
\midrule
\rowcolor{OursBand}
\textbf{GRPO + \evohint{}} & 36.7 & 80.1 & 67.0 & 40.7 & 82.1 & 52.4 \\

\bottomrule
\end{tabularx}
\endgroup
\end{minipage}
\end{table}
\endgroup

\textbf{OPSD compatibility.}
Figure~\ref{fig:objective-ablation} shows improvements with both SDAR~\citep{sdar} and RLSD~\citep{rlsd}, supporting learned hints with gated supervision and advantage reweighting. Gains are larger with RLSD on both WebShop metrics.
\begingroup
\setlength{\intextsep}{4pt}
\setlength{\abovecaptionskip}{5pt}
\setlength{\parskip}{0pt}
\begin{figure}[H]
\centering
\includegraphics[width=0.95\linewidth]{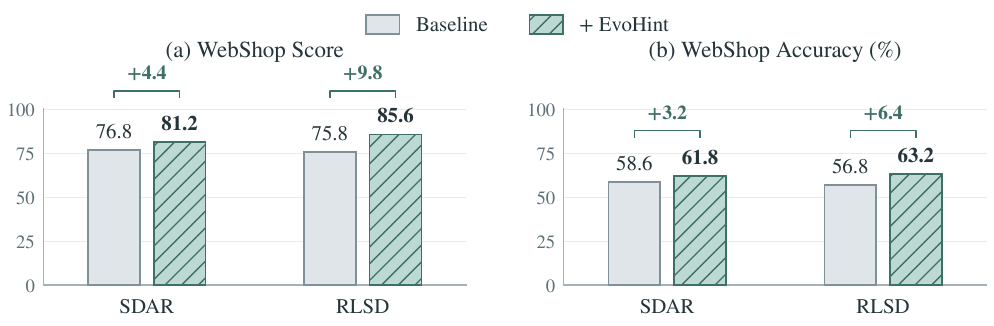}
\caption{\textbf{OPSD compatibility on WebShop.} Qwen3-1.7B; the SDAR baseline is from \citet{sdar}. Hatched bars denote +\evohint{}, and brackets show absolute gains over each baseline.}
\label{fig:objective-ablation}
\end{figure}
\endgroup

\par

\FloatBarrier
\section{Conclusion}
An agent's first attempt can reveal where it needs help. Its next attempts provide a way to test which hint helps it succeed. \evohint{} uses this feedback to train a hint generator and to retain useful hints for future tasks. On WebShop, the agent performs better when the generator sees its attempt, and performance drops when the generator loses access to hint memory during training. In evaluations without hints, agents trained with \evohint{} outperform the RLSD baseline on Search-QA, WebShop, and mathematical reasoning.

\bibliography{iclr2027_conference}
\bibliographystyle{salesforce}

\clearpage
\appendix
\raggedbottom
\etocdepthtag.toc{appendix}
\begingroup
\small
\hypersetup{hidelinks,linktoc=all}
\etocsettagdepth{main}{none}
\etocsettagdepth{appendix}{subsection}
\etocsettocstyle{\section*{Appendix Contents}}{}
\tableofcontents
\endgroup
\bigskip
\section{Algorithms}
\label{app:algorithms}
We describe the \evohint{} training procedure, followed by its generator and memory updates, self-distillation instantiations, and agent-update interfaces. Baseline algorithms use the same notation to make their supervision sources explicit. All losses aggregate only valid response tokens. A rollout denotes either a mathematical solution or an interactive trajectory.

\subsection{Policy-Gradient Loss Used by Both Policies}
\label{app:policy-optimization}
We use $\mathcal L_{\mathrm{PG}}(\psi;A)$ to denote a clipped policy-gradient
loss for the policy being updated. Let $q_\psi$ generate token $u_{i,t}$ under
context $d_{i,t}$, and let $\psi_{\mathrm{old}}$ denote its sampling-time weights.
The probability ratio is
\begin{equation}
 r_{i,t}(\psi)=\frac{q_\psi(u_{i,t}\mid d_{i,t})}
 {q_{\psi_{\mathrm{old}}}(u_{i,t}\mid d_{i,t})}.
 \label{eq:policy-ratio}
\end{equation}
For token advantages $A_{i,t}$, the standard clipped surrogate is
\begin{equation}
 \mathcal L_{\mathrm{PG}}(\psi;A)
 =-\operatorname{Agg}_{i,t}\!\left[\min\!\left\{r_{i,t}(\psi)A_{i,t},
 \clip(r_{i,t}(\psi),1-\epsilon_-,1+\epsilon_+)A_{i,t}\right\}\right].
 \label{eq:pg}
\end{equation}
The aggregation $\operatorname{Agg}_{i,t}$ is the masked empirical average over valid response tokens. For token-mean reduction, $\operatorname{Agg}[f]=\sum_{i,t}m_{i,t}f_{i,t}/\sum_{i,t}m_{i,t}$, where $m_{i,t}$ is the response mask. The implementation also
applies dual clipping: for $A_{i,t}<0$, the quantity inside the aggregation is
lower-bounded by $cA_{i,t}$ with $c>1$. Outcome-based group advantages follow GRPO~\citep{grpo}.

For the \textbf{agent}, $q_\psi=\pi_\theta$, $u_{i,t}=y_{i,t}$, and
$d_{i,t}=s_{i,t}$ for hint-free trajectories and $d_{i,t}=(s_{i,t},z_i)$ for reused hint-conditioned trajectories. The hint remains in both the numerator and denominator contexts for hint-conditioned trajectories. On hint-free trajectories, GRPO uses ordinary reward-derived advantages without teacher scoring; SDAR retains the reward-derived advantages and adds its gated
auxiliary; RLSD supplies $\widetilde A_{i,t}$ from Eq.~(\ref{eq:rlsd}).
For the \textbf{generator}, $q_\psi=G_\phi$, the generated tokens belong to a
reflective hint, and the conditioning context contains the retrieved memory,
attempt context, and preceding hint tokens. Each hint's advantage $A_g^G$ from
Eq.~(\ref{eq:hint-reward}) is broadcast to its tokens. Thus generator probability
ratios use $G_\phi/G_{\phi_{\mathrm{old}}}$; agent ratios use
$\pi_\theta/\pi_{\theta_{\mathrm{old}}}$.

\clearpage
\subsection{\evohint{} Training}
\label{app:algorithm-overview}
Algorithm~\ref{alg:evohint} shows the schedule with both policies updated in each iteration. The generator produces reflective hints from a task, an agent attempt, and retrieved memory. $\operatorname{AgentUpdate}$ follows Eq.~(\ref{eq:agent-update-general}): ordinary policy-gradient losses for GRPO, or Algorithm~\ref{alg:sdar-update} or~\ref{alg:rlsd-update} for OPSD. Hint-conditioned rollout reuse supplies hint-conditioned trajectories alongside the original hint-free trajectories. GRPO + \evohint{} enables reuse; scoring hints and teacher probabilities are needed only for OPSD.

\begin{algorithm}[H]
\caption{\evohint{}: reflective co-evolution with persistent memory}
\label{alg:evohint}
\small
\begin{algorithmic}[1]
\Require Agent $\pi_\theta$, generator $G_\phi$, memory $\mathcal M_0$, task distribution $\mathcal D$; rollout counts $N,H,K$; agent objective; hint-conditioned rollout reuse flag $u$ ($u=1$ for GRPO + \evohint{})
\Ensure Trained agent $\pi_\theta$ and memory $\mathcal M_T$
\For{iteration $m=0,\ldots,T-1$}
    \State Sample task batch $\mathcal B_m$; snapshot $\theta_{\mathrm{old}}\gets\theta$
    \State Initialize hint-free batch $\mathcal P\gets\varnothing$ and task-indexed attempt contexts $\mathcal C_m\gets\varnothing$
    \For{task $x\in\mathcal B_m$}
        \State Retrieve up to three entries by positive cosine similarity; set $b_m(x)\gets\mathcal M_m(x)$
        \State Update retrieval counts and entry values
        \State Sample $N$ hint-free attempts with $\pi_{\theta_{\mathrm{old}}}(\cdot\mid x)$ and evaluate rewards
        \State Store task-and-attempt contexts $\mathcal C_m(x)\gets\{(x,\tau'_i)\}_{i=1}^{N}$
        \State Cache sampling-time log probabilities for the hint-free attempts
        \If{the agent objective uses OPSD}
            \State Generate reflective scoring hints with $G_\phi(\cdot\mid b_m(x),c^{\mathrm{att}})$ for each $c^{\mathrm{att}}\in\mathcal C_m(x)$
            \State Cache detached teacher scores using Eq.~(\ref{eq:agent-scores})
        \EndIf
        \State Add attempts, rewards, contexts, and cached scores to $\mathcal P$
    \EndFor
    \If{$u=0$}
        \State $\theta\gets\Call{AgentUpdate}{\theta,\mathcal P,\varnothing}$
    \EndIf
    \State Freeze the agent for this generator update
    \State $(\phi,\mathcal H,\mathcal R)\gets\Call{GeneratorUpdate}{\phi,\theta,\mathcal B_m,b_m,\mathcal C_m,H,K}$
    \State $\mathcal M_{m+1}\gets\Call{MemoryUpdate}{\mathcal M_m,\mathcal H}$
    \If{$u=1$}
        \State $\theta\gets\Call{AgentUpdate}{\theta,\mathcal P,\mathcal R}$
    \EndIf
\EndFor
\State \Return $(\pi_\theta,\mathcal M_T)$ \Comment{Standalone or frozen-memory inference}
\end{algorithmic}
\end{algorithm}

The agent update precedes generator learning when hint-conditioned rollout reuse is disabled. With reuse, generator evaluation comes first so its trajectories are available to the agent update. Agent weights remain fixed during generator evaluation, which uses the previously collected attempt contexts. Sampling-time weights and detached scores are refreshed for each new batch.

\clearpage
\subsection{Generator Learning and Memory Updates}
\label{app:algorithm-generator}
Algorithm~\ref{alg:generator-update} evaluates hints through fresh attempts on the same task. $\mathcal H$ records candidate hints and outcomes for the acceptance rule; $\mathcal R$ retains the hint-conditioned trajectories and their sampling-time log probabilities for possible reuse.

\begin{algorithm}[H]
\caption{GeneratorUpdate: outcome-based reflective hint learning}
\label{alg:generator-update}
\small
\begin{algorithmic}[1]
\Require Generator $G_\phi$, fixed agent $\pi_\theta$, tasks $\mathcal B$, retrieved memory $b$, task-indexed attempt contexts $\mathcal C$, counts $H,K$
\Ensure Updated $\phi$, hint records $\mathcal H$, hint-conditioned rollout batch $\mathcal R$
\State Snapshot $\phi_{\mathrm{old}}\gets\phi$; initialize $\mathcal H,\mathcal R\gets\varnothing$
\For{task $x\in\mathcal B$}
    \State Select a shared attempt context $c_x^{\mathrm{att}}\in\mathcal C(x)$
    \State Sample $z_{1:H}\sim G_{\phi_{\mathrm{old}}}(\cdot\mid b(x),c_x^{\mathrm{att}})$; cache hint log probabilities
    \For{$g=1,\ldots,H$}
        \State Generate $K$ fresh attempts $\tau^{z_g,k}\sim\pi_\theta(\cdot\mid x,z_g)$
        \State Evaluate $R(\tau^{z_g,k})$; compute $\widehat r_g=K^{-1}\sum_k R(\tau^{z_g,k})$
        \State Retain the trajectories selected for reuse, their rewards, hint-conditioned contexts, and old log probabilities in $\mathcal R$
        \State Append $(x,c_x^{\mathrm{att}},z_g,\widehat r_g)$ and acceptance-rule inputs to $\mathcal H$
    \EndFor
    \State Compute $A_g^G$ using Eq.~(\ref{eq:hint-reward}) for $H\geq2$; otherwise set $A_g^G=0$
    \State Broadcast each $A_g^G$ to the tokens of its hint
\EndFor
\State Update $\phi$ with $\mathcal L_{\mathrm{PG}}(\phi;A^G)$, using ratios against $G_{\phi_{\mathrm{old}}}$
\State \Return $(\phi,\mathcal H,\mathcal R)$
\end{algorithmic}
\end{algorithm}

\begin{algorithm}[H]
\caption{MemoryUpdate: outcome-selected hint retention}
\label{alg:memory-update}
\small
\begin{algorithmic}[1]
\Require Memory $\mathcal M$, evaluated hints $\mathcal H$, acceptance rule $a_m$, capacity $C=300$, duplicate threshold $d=0.85$, smoothing $\epsilon>0$, age-grace rule
\Ensure Updated memory $\mathcal M'$
\State $\mathcal M'\gets\mathcal M$
\For{candidate record $h=(x,c_x^{\mathrm{att}},z,\widehat r,\ldots)\in\mathcal H$}
    \If{$a_m(h)=1$}
        \State Embed $z$; find the stored hint entry $e$ with highest cosine similarity, if one exists
        \If{$e$ exists and similarity exceeds $d$}
            \State Increment $n_{\mathrm{helped}}(e)$
        \Else
            \If{$|\mathcal M'|=C$}
                \State Evict the lowest-value age-eligible entry; use all entries if none is eligible
            \EndIf
            \State Insert $z$ with $n_{\mathrm{helped}}=1$, $n_{\mathrm{retrieved}}=0$, and its insertion time
        \EndIf
        \State Refresh affected values $v(e)=n_{\mathrm{helped}}(e)/(n_{\mathrm{retrieved}}(e)+\epsilon)$
    \EndIf
\EndFor
\State \Return $\mathcal M'$
\end{algorithmic}
\end{algorithm}

The acceptance rule is the outcome-based gate described in Section~\ref{sec:memory}. Retrieval increments usage counts, while accepted duplicate hints reinforce existing entries. The no-memory ablation skips retrieval and memory updates.

\clearpage
\subsection{Self-Distillation Instantiations}
\label{app:agent-objectives}
This section specifies the optional OPSD-based updates used in Section~\ref{sec:agent}. All scores and losses below refer to the hint-free batch $\mathcal P$; hint-conditioned trajectories retain the reward-only loss in Eq.~(\ref{eq:agent-update-general}). The generator and memory are fixed during these updates.

Hint-free agent attempts are sampled from the policy snapshot $\theta_{\mathrm{old}}$, and for each response $i$ the generator produces one reflective hint $z_i$ conditioned on the task $x$, the response itself as the agent attempt, and the retrieved hints $\mathcal{M}(x)$. For each sampled token, we compute three log-probabilities, where $\operatorname{sg}$ denotes stop-gradient:
\begin{align}
    \ell^{\mathrm{old}}_{i,t} &= \log\pi_{\theta_{\mathrm{old}}}(y_{i,t}\mid s_{i,t}), \notag\\
    \ell^S_{i,t}(\theta) &= \log\pi_\theta(y_{i,t}\mid s_{i,t}), \notag\\
    \ell^T_{i,t} &= \sg\!\left[\log\pi_{\theta_{\mathrm{old}}}(y_{i,t}\mid s_{i,t},z_i)\right].
    \label{eq:agent-scores}\\
\intertext{The teacher and old-policy scores are cached, while $\ell^S_{i,t}(\theta)$ is recomputed during the agent update. Let $A_i$ denote the fixed outcome-reward advantage for response $i$, broadcast to its generated tokens, and let $A$ collect these advantages. We use two objectives for the hint-free trajectories.
\endgraf\smallskip\noindent\textbf{SDAR-style gated supervision.} With $\sigma$ denoting the sigmoid function,}
    g_{i,t} &= \sg\!\left[\sigma\!\left(\beta\left(\ell^T_{i,t}-\ell^S_{i,t}(\theta)\right)\right)\right], \notag\\
    \mathcal L_{\mathrm{SDAR}} &= \operatorname{Agg}_{i,t}\!\left[g_{i,t}\left(\ell^T_{i,t}-\ell^S_{i,t}(\theta)\right)\right], \notag\\
    \mathcal L_S &= \mathcal L_{\mathrm{PG}}(\theta;A)+\alpha\mathcal L_{\mathrm{SDAR}}.
    \label{eq:sdar}\\
\intertext{Following \citet{sdar}, we use $\alpha=0.01$ and $\beta=5$. Both the gate and teacher score are detached, so the auxiliary gradient on the fixed batch is $-\operatorname{Agg}_{i,t}[g_{i,t}\nabla_\theta\ell^S_{i,t}]$.
\endgraf\smallskip\noindent\textbf{RLSD-style advantage reweighting.} RLSD uses the teacher--old-policy difference $\delta_{i,t}=\ell^T_{i,t}-\ell^{\mathrm{old}}_{i,t}$ to reweight the reward advantage:}
    w_{i,t} &= \clip\!\left(\exp(\operatorname{sign}(A_i)\delta_{i,t}),\;1-\epsilon_w,\;1+\epsilon_w\right), \notag\\
    \lambda_s &= \lambda_0\max(0,1-s/W), \notag\\
    \widetilde A_{i,t} &= A_i\bigl[(1-\lambda_s)+\lambda_s w_{i,t}\bigr], \notag\\
    \mathcal L_{\mathrm{RLSD}} &= \mathcal L_{\mathrm{PG}}(\theta;\widetilde A).
    \label{eq:rlsd}
\end{align}
Here $s\geq0$ is the training step; the cached scores and $\widetilde A$ remain fixed during the agent update. We use $\lambda_0=0.5$, $W=100$, and $\epsilon_w=0.2$. The multiplier $(1-\lambda_s)+\lambda_s w_{i,t}$ lies in $[1-\lambda_s\epsilon_w,1+\lambda_s\epsilon_w]$ and is strictly positive for these settings, so it never reverses the sign of the advantage. The distillation contribution decays linearly to zero by step $W$.

\clearpage
\subsection{Agent Updates: GRPO, SDAR, and RLSD}
\label{app:algorithm-agent}
For reward-only GRPO, compute reward-derived advantages separately for the hint-free batch $\mathcal P$ and hint-conditioned batch $\mathcal R$. In each optimization minibatch, set $\mathcal L_{\mathrm{free}}=\mathcal L_{\mathrm{PG}}^{\mathcal P}(\theta;A^{\mathcal P})$ and $\mathcal L_{\mathrm{hint}}=\mathcal L_{\mathrm{PG}}^{\mathcal R}(\theta;A^{\mathcal R})$, and minimize their combined loss as in Eq.~(\ref{eq:agent-update-general}). Each batch retains its sampling contexts and old-policy probabilities. GRPO + \evohint{} uses both batches without teacher scoring.

For SDAR and RLSD, the inputs below are a hint-free on-policy batch $\mathcal P$ with cached scores from Eq.~(\ref{eq:agent-scores}), reward-derived advantages $A$, and an optional hint-conditioned rollout batch $\mathcal R$. \evohint{} supplies reflective hints to the scoring teacher. For the corresponding baseline, the teacher context comes from that baseline's fixed guidance procedure. The teacher scores remain detached throughout the update.

We write $\operatorname{Combine}$ for masked empirical aggregation over hint-free and hint-conditioned trajectories. When $\mathcal R=\varnothing$, set $\mathcal L_{\mathrm{hint}}=0$ and return the hint-free loss. Otherwise, the hint-conditioned trajectories contribute ordinary policy-gradient loss using their hint-conditioned sampling contexts and sampling-time probabilities.

\begin{algorithm}[H]
\caption{AgentUpdate with SDAR-style gated supervision}
\label{alg:sdar-update}
\small
\begin{algorithmic}[1]
\Require $\theta$, hint-free batch $\mathcal P$, hint-conditioned rollout batch $\mathcal R$, coefficients $\alpha,\beta$
\Ensure Updated agent parameters $\theta$
\State Compute reward-derived advantages for $\mathcal P$ and, if present, $\mathcal R$
\For{optimization minibatch}
    \State Recompute $\ell^S_{i,t}(\theta)$ on hint-free agent tokens
    \State $g_{i,t}\gets\sg[\sigma(\beta(\ell^T_{i,t}-\sg[\ell^S_{i,t}(\theta)]))]$
    \State $\mathcal L_{\mathrm{gate}}\gets\operatorname{Agg}_{\mathcal P}[g_{i,t}(\ell^T_{i,t}-\ell^S_{i,t}(\theta))]$
    \State $\mathcal L_{\mathrm{free}}\gets\mathcal L_{\mathrm{PG}}^{\mathcal P}(\theta;A)+\alpha\mathcal L_{\mathrm{gate}}$
    \State Form $\mathcal L_{\mathrm{hint}}\gets\mathcal L_{\mathrm{PG}}^{\mathcal R}(\theta;A^{\mathcal R})$ if hint-conditioned rollouts are present
    \State Update $\theta$ to minimize $\operatorname{Combine}(\mathcal L_{\mathrm{free}},\mathcal L_{\mathrm{hint}})$
\EndFor
\State \Return $\theta$
\end{algorithmic}
\end{algorithm}

\begin{algorithm}[H]
\caption{AgentUpdate with RLSD-style advantage reweighting}
\label{alg:rlsd-update}
\small
\begin{algorithmic}[1]
\Require $\theta$, hint-free batch $\mathcal P$, hint-conditioned rollout batch $\mathcal R$, step $s$, $\lambda_0,W,\epsilon_w$
\Ensure Updated agent parameters $\theta$
\State Compute reward-derived advantages for $\mathcal P$ and, if present, $\mathcal R$
\State $\lambda_s\gets\lambda_0\max(0,1-s/W)$
\For{hint-free response token $(i,t)$}
    \State $\delta_{i,t}\gets\ell^T_{i,t}-\ell^{\mathrm{old}}_{i,t}$
    \State $w_{i,t}\gets\clip(\exp(\operatorname{sign}(A_i)\delta_{i,t}),1-\epsilon_w,1+\epsilon_w)$
    \State $\widetilde A_{i,t}\gets A_i[(1-\lambda_s)+\lambda_s w_{i,t}]$
\EndFor
\For{optimization minibatch}
    \State $\mathcal L_{\mathrm{free}}\gets\mathcal L_{\mathrm{PG}}^{\mathcal P}(\theta;\widetilde A)$
    \State Form $\mathcal L_{\mathrm{hint}}\gets\mathcal L_{\mathrm{PG}}^{\mathcal R}(\theta;A^{\mathcal R})$ if hint-conditioned rollouts are present
    \State Update $\theta$ to minimize $\operatorname{Combine}(\mathcal L_{\mathrm{free}},\mathcal L_{\mathrm{hint}})$
\EndFor
\State \Return $\theta$
\end{algorithmic}
\end{algorithm}

In both algorithms, $\mathcal L_{\mathrm{PG}}$ uses the current-to-sampling-policy ratios of the policy being updated. Losses are aggregated over valid response tokens from hint-free and hint-conditioned trajectories.

\clearpage
\subsection{Baseline Training Algorithms}
\label{app:algorithm-baselines}
Algorithms~\ref{alg:grpo}--\ref{alg:grpo-opsd} summarize the baseline update rules using the same rollout notation, following \citet{sdar}. Teacher construction for our agentic RLSD and SDAR baselines is specified in Section~\ref{sec:exp-setup}; their losses are given in Appendix~\ref{app:agent-objectives}. SDAR and RLSD use Algorithms~\ref{alg:sdar-update} and~\ref{alg:rlsd-update} with their baseline teacher context and no \evohint{} hint-conditioned rollout batch.

Let $\mathcal L_D(\theta;\mathcal P,T)$ denote the baseline's on-policy distillation objective for teacher $T$. Teacher outputs are detached. The teacher may be a fixed reference or a privileged-context self-teacher, as specified by the baseline.

\begin{algorithm}[H]
\caption{GRPO: outcome-based policy optimization}
\label{alg:grpo}
\small
\begin{algorithmic}[1]
\Require Agent $\pi_\theta$, tasks $\mathcal D$, rollouts per task $N$, clipping bounds $\epsilon_-,\epsilon_+$
\Ensure Trained agent $\pi_\theta$
\For{training iteration}
    \State Snapshot $\theta_{\mathrm{old}}\gets\theta$; sample a task batch
    \State Generate $N$ attempts per task with $\pi_{\theta_{\mathrm{old}}}$; evaluate task rewards
    \State Compute within-task reward advantages; broadcast them to valid response tokens
    \State Cache sampling-time log probabilities and response masks
    \For{optimization minibatch}
        \State Compute current-to-sampling-policy probability ratios on the sampled tokens
        \State Update $\theta$ with the clipped loss $\mathcal L_{\mathrm{PG}}(\theta;A)$
    \EndFor
\EndFor
\State \Return $\pi_\theta$
\end{algorithmic}
\end{algorithm}

\begin{algorithm}[H]
\caption{OPSD: on-policy distillation without an outcome-policy loss}
\label{alg:opsd}
\small
\begin{algorithmic}[1]
\Require Agent $\pi_\theta$, tasks $\mathcal D$, rollouts per task $N$, teacher-context procedure, distillation coefficient $\alpha$
\Ensure Trained agent $\pi_\theta$
\For{training iteration}
    \State Snapshot $\theta_{\mathrm{old}}\gets\theta$; sample a task batch
    \State Collect $\mathcal P$ with $N$ hint-free attempts per task from $\pi_{\theta_{\mathrm{old}}}$
    \State Construct the prescribed teacher $T$ and obtain detached outputs on agent prefixes
    \For{optimization minibatch}
        \State Compute $\mathcal L_D(\theta;\mathcal P,T)$ with the prescribed distillation estimator
        \State Update $\theta$ to minimize $\alpha\mathcal L_D$
    \EndFor
\EndFor
\State \Return $\pi_\theta$
\end{algorithmic}
\end{algorithm}

\clearpage
\begin{algorithm}[H]
\caption{Skill-SD: skill-conditioned distillation with outcome-based RL}
\label{alg:skillsd}
\small
\begin{algorithmic}[1]
\Require Agent $\pi_\theta$, tasks $\mathcal D$, skill library, rollouts per task $N$, distillation schedule $\lambda_s$
\Ensure Trained agent $\pi_\theta$
\For{training iteration $s$}
    \State Snapshot $\theta_{\mathrm{old}}\gets\theta$; sample tasks and retrieve task-relevant skills
    \State Collect $N$ hint-free attempts per task, rewards, old log probabilities, and advantages $A$
    \State Cache detached skill-conditioned self-teacher scores $\ell^T_{i,t}$
    \For{optimization minibatch}
        \State Recompute agent scores $\ell^S_{i,t}(\theta)$
        \State $d_{i,t}\gets\ell^S_{i,t}(\theta)-\ell^T_{i,t}$
        \State $k_{i,t}\gets\exp(-d_{i,t})-1+d_{i,t}$
        \State $\rho_{i,t}\gets\exp(\ell^S_{i,t}(\theta)-\ell^{\mathrm{old}}_{i,t})$
        \State $\mathcal L_D\gets\operatorname{Agg}[\rho_{i,t}k_{i,t}]$
        \State Update $\theta$ with $\mathcal L_{\mathrm{PG}}(\theta;A)+\lambda_s\mathcal L_D$
    \EndFor
\EndFor
\State \Return $\pi_\theta$
\end{algorithmic}
\end{algorithm}

Algorithm~\ref{alg:skillsd} displays the importance-weighted $K_3$ estimator used by the Skill-SD implementation. The token ratio corrects the sampled action distribution at each fixed prefix.

\begin{algorithm}[H]
\caption{GRPO+OPSD: additive outcome and distillation objectives}
\label{alg:grpo-opsd}
\small
\begin{algorithmic}[1]
\Require Agent $\pi_\theta$, tasks $\mathcal D$, rollouts per task $N$, teacher-context procedure, coefficient $\alpha$
\Ensure Trained agent $\pi_\theta$
\For{training iteration}
    \State Snapshot $\theta_{\mathrm{old}}\gets\theta$; sample a task batch
    \State Collect $\mathcal P$ with $N$ hint-free attempts per task and evaluate rewards
    \State Compute group-relative advantages $A$ and cache old log probabilities
    \State Construct teacher $T$; cache detached outputs on the same agent prefixes
    \For{optimization minibatch}
        \State Compute $\mathcal L_{\mathrm{PG}}(\theta;A)$ and $\mathcal L_D(\theta;\mathcal P,T)$
        \State Update $\theta$ to minimize $\mathcal L_{\mathrm{PG}}+\alpha\mathcal L_D$
    \EndFor
\EndFor
\State \Return $\pi_\theta$
\end{algorithmic}
\end{algorithm}

Skill-GRPO uses Algorithm~\ref{alg:grpo} with retrieved skills in the rollout context. Base performs no task-specific updates. For mathematical reasoning, GRPO+SDPO combines outcome-based RL with Self-Distillation Policy Optimization~\citep{sdpo}, using a successful-rollout-conditioned teacher and KL estimator following the setup of \citet{rise}.

\end{document}